\documentclass[11pt]{article}
\usepackage[a4paper,margin=2.5cm]{geometry}
\usepackage[T1]{fontenc}
\usepackage{xcolor}
\usepackage{lmodern,microtype,booktabs,graphicx,url,hyperref,amsmath}
\usepackage[numbers,sort&compress]{natbib}
\hypersetup{colorlinks=true,linkcolor=blue!50!black,citecolor=blue!50!black,urlcolor=blue!50!black}
\newcommand{\pa}{Perso-Arabic}

\title{Ba-Lipi: How Much Do Language Models Lose When Sindhi Is Written in Roman Letters?}
\author{Ali Nawaz$^{1}$\thanks{Corresponding author. ORCID 0009-0006-0924-4476.}\\ \small\texttt{alinawaz.code@gmail.com}
\and Muqadas Fareed\\ \small\texttt{muqadasfareed13115@gmail.com}
\and Ameer Amanullah Sanjrani\\ \small\texttt{ameer.sanjrani38@gmail.com}\\[4pt]
\small $^{1}$The Shaikh Ayaz University, Shikarpur}
\date{December 2026}
\begin{document}
\maketitle

\begin{abstract}
Sindhi is written in a Perso-Arabic script in print and is also typed in Roman letters. We did not find evaluations of language models on the second form for Sindhi. We build Ba-Lipi, a benchmark of 2{,}000 sentence-completion items in which the same sentence, with the same four candidate endings, is given in both scripts, and we score five open models of 2B to 4B parameters by the likelihood they assign to each ending. Across the five models, accuracy is on average 10.1 points lower in Roman script (95\% interval 8.4 to 11.9), and the size of the drop ranges from 22.6 points for Gemma 4 E4B to $-0.9$ for Tiny Aya Base, which does not list Sindhi. Roman accuracy (44 to 50\%) stays close to a simple character-trigram baseline that uses no model (45\%). Converting the Roman text back to Perso-Arabic script with a transliterator we trained recovers on average 5.8 points, about 57\% of the gap under the primary score (29\% to 57\% across three scoring rules), and the remaining gap is smaller for items that convert more accurately. The gap sits on items that a simple character-overlap baseline gets wrong (17.0 points on 825 such items) and is absent on the 616 items that it gets right. A check with 300 items from Wikipedia articles created after all five models were released did not detect a memorization effect on \pa{} accuracy, though it has little power. A native speaker who answered 50 items got 23 of 25 right in each script. We release the data, code, transliterator and all per-item results.
\end{abstract}

\section{Introduction}
Sindhi is spoken by millions of people in Pakistan and India. It is written in a Perso-Arabic script in print and on Wikipedia. Like other South Asian languages, it is also typed in Roman letters \citep{roark2020dakshina}. The Roman form has no single standard: spelling follows how the writer hears the word.

Most evaluation of language models for low-resource languages uses the standard script. A model that handles standard-script Sindhi well may still fail on the text people actually type. Work on other South Asian languages points the same way. Health messages in Roman script are triaged less accurately than the same messages in native script \citep{khullar2025scriptgap}, and Roman script can lower token cost and help some tasks once a model is trained on it \citep{husain2024romansetu}. We did not find a benchmark that gives Sindhi sentences in both scripts for model evaluation.

We ask three questions.
\begin{enumerate}
\item How much lower is accuracy on Roman Sindhi than on \pa{} Sindhi, for the same sentences?
\item Do the models that lose most also pay a larger token cost in one script?
\item If Roman text is first converted back to \pa{} script, how much of the loss returns?
\end{enumerate}
The primary comparison, the mean gap across models with a paired bootstrap interval, was fixed in a configuration file before the full run (Section~\ref{sec:setup}). Everything else we report is exploratory, and we say so where it matters.

Our contributions are:
(i) Ba-Lipi, a paired two-script benchmark with 2{,}000 main items, a transliterated version of the Roman text, and 300 items for a memorization check;
(ii) a measurement of the script gap in five models and of how much a transliteration step recovers;
(iii) three controls: a no-model baseline, a test on text created after the models were released, and a native-speaker reference;
(iv) all code, data and per-item results, archived with a DOI.

\section{Related work}
\paragraph{Roman-script South Asian text.} The Dakshina dataset gives Wikipedia sentences in native script for 12 South Asian languages, including Sindhi, together with romanizations written by native speakers, and reports baselines for transliteration and language modeling \citep{roark2020dakshina}. We use its Sindhi sentences as the source of our items. Bhasha-Abhijnaanam covers language identification for native and Roman text in 22 Indic languages, with Sindhi in both forms \citep{madhani2023bhasha}. Identification does not test whether a model understands the text.

\paragraph{Native versus Roman script in language models.} \citet{khullar2025scriptgap} test language models on maternal-health triage messages in five Indian languages and Nepali and find consistently lower performance on Roman messages, with a gap up to 24 points. \citet{husain2024romansetu} continue pretraining Llama~2 on romanized text and report 2 to 4 times fewer tokens per word and performance that matches or beats native script on several tasks. Indi-RomCoM tests instruction following on romanized Indic-English code-mixed input in four Indic languages \citep{das2026indiromcom}. Our setting differs in three ways: the language is Sindhi, no model is trained or adapted, and the two scripts carry exactly the same sentences and candidate answers.

\paragraph{Sindhi language models.} SindhiLLM adapts TinyLlama to Sindhi and includes a small Roman-to-Sindhi transliteration test of 200 pairs, on which the base model scores near zero \citep{jamali2026sindhillm}. A Sindhi tokenizer study by some of the present authors measures token counts in \pa{} script only and does not test downstream tasks \citep{nawaz2026tokenizer}. These works do not compare model accuracy across the two scripts.

\paragraph{Likelihood scoring.} Comparing candidate continuations by log-likelihood is sensitive to how common the continuation is on its own. Subtracting the continuation's likelihood without context, a pointwise mutual information (PMI) score, reduces this problem \citep{holtzman2021surface}. We use it as our primary score.

\section{Task and data}
\paragraph{Items.} We start from the Sindhi sentences in Dakshina in which the \pa{} and Roman versions have the same number of words, and keep those with 10 to 30 words and no duplicate \pa{} text. Each sentence is cut in the middle. The first half is the context and the second half is the true ending. Three wrong endings are the second halves of other sentences whose length is within two words of the true sentence. The same sentences and the same wrong endings are used in both scripts, so the two versions of an item differ only in script. Chance is 25\%. We sampled 2{,}000 items with a fixed seed and excluded 100 sentences used in a pilot. The correct answer sits at each of the four positions 462 to 517 times.

\paragraph{Transliterated version.} For each item we also build a version in which the Roman text is converted back to \pa{} script by a model (Section~\ref{sec:translit}). This text is model output and contains conversion errors.

\paragraph{Fresh items.} To check whether models have memorized the source Wikipedia text, we built 300 \pa{} items the same way from the introductions of Sindhi Wikipedia articles whose first revision is dated 2026-07-01 or later, after the release of every model we test. We removed sentences with Latin letters, sentences found in Dakshina, repeated sentences, and sentences that open with a phrase shared by five or more candidates (stub articles built from a template).

\section{Experimental setup}\label{sec:setup}
\paragraph{Models.} We score five open models that fit on one 16~GB GPU in half precision: Qwen3-4B \citep{yang2025qwen3}, Qwen3.5-2B-Base and Qwen3.5-4B-Base \citep{qwen35}, Gemma 4 E4B \citep{gemma4}, and Tiny Aya Base \citep{salamanca2026tinyaya}. Their release dates (a technical report of May 2025 for Qwen3, February 2026 for Tiny Aya, March 2026 for Qwen3.5, April 2026 for Gemma 4) all precede the fresh items. The set mixes one post-trained model (Qwen3-4B, kept from our pilot) with base models, and for Gemma 4 E4B the model card does not say clearly whether it is a base or an instruction-tuned checkpoint. Tiny Aya Base does not list Sindhi among its 70 languages. These choices limit what the model comparison can show (Section~\ref{sec:limits}).

\paragraph{Scoring.} For each item and each script, a model scores each of the four endings by the log-likelihood of the ending given the context. The primary score subtracts the log-likelihood of the ending without context (PMI). The model picks the highest-scoring ending. As sensitivity checks we also report the raw log-likelihood (\textit{raw}) and the per-token average (\textit{len}). There is no prompt.

\paragraph{Statistics.} The primary quantity is the mean over models of the accuracy gap (\pa{} minus Roman). We estimate its 95\% interval with a paired bootstrap over items, 10{,}000 resamples, taking percentile intervals \citep{efron1993bootstrap}. Intervals for the mean cover these five models only. They do not describe how other models would behave. Per-model results are exploratory.

\paragraph{Transliterator.}\label{sec:translit} We fine-tuned ByT5-small \citep{xue2022byt5} on the Dakshina Sindhi word lists to convert a Roman word to \pa{} script. Its word accuracy on the development words is 39.2\%. We add a lookup of the most frequent native word for each Roman spelling, built from Dakshina sentences that are not among our items, and rule-based handling of punctuation and tatweel. On 584 development sentences, which we also used to choose the lookup threshold, the model alone reached 50.7\% word accuracy and the model with lookup 82.5\%. On the item words (87{,}216 words, with 1{,}319 words left unconverted and skipped), word accuracy is 87.2\% and character error rate 7.7\%. The figure is 90.4\% for words whose Roman spelling occurs in the transliterator's training word lists and 84.0\% for the others (character error rate 9.1\%). Our first version scored 52.0\% by a flawed metric that treated two Sindhi letters as punctuation; the corrected figure was 49.2\%. We built the lookup and the rules after reading this version's errors, but before any language model scored transliterated text. Among 400 sampled items, 10 had a sentence in the transliterator's training data that shared at least half of their words, 4 at least 70\% and none 90\%, so memorization of item sentences by the transliterator is unlikely to explain its accuracy.

\paragraph{No-model baselines.} After seeing the results we added baselines that use no language model, to measure how much of the task can be solved from surface cues: overlap of character trigrams between the context and each ending, overlap of whole words, and the longest or shortest ending. These were defined after the model results, so comparisons with them are exploratory.

\paragraph{Additional analyses.} After reading the first results we added three analyses, so they are exploratory. (i) We split items by whether the character-trigram baseline answers them correctly, using no model output, and compute the gap in each part. (ii) We run McNemar exact tests per model on the paired Perso-Arabic and Roman outcomes, with Holm correction over the five models. (iii) We fit logistic regressions on item-level correctness with model fixed effects and standard errors clustered by item.

\paragraph{Human reference.} Two native speakers answered items. One answered 30 pilot items. A second, who used no model or dictionary, from the Shikarpur and Larkana dialect area and a member of the project team, answered 50 randomly chosen main items blind, 25 shown in each script, with no item in both scripts.

\paragraph{Reproducibility.} Experiments ran on Kaggle T4 GPUs. Item files carry SHA-256 hashes in the data card. Code, configuration, data and all per-item model scores are in the repository \citep{balipi2026}. The additional analyses run with the command \texttt{balipi extra}.

\section{Results}
\subsection{Script gap}\label{sec:gap}
\begin{figure}[t]\centering\includegraphics[width=.92\linewidth]{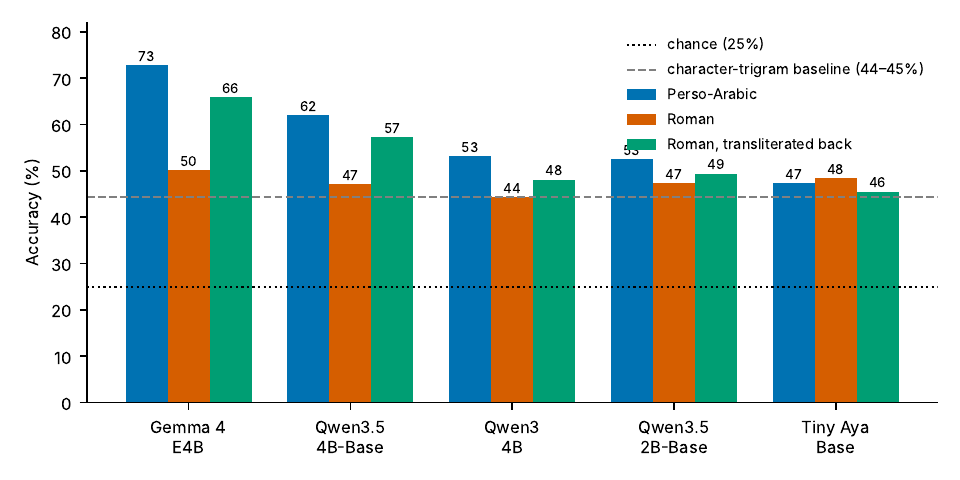}
\caption{Accuracy by script and model on 2{,}000 items. Chance is 25\%. The dashed line is the character-trigram baseline for \pa{} script (44.4\%); the Roman baseline is 45.1\%.}\label{fig:acc}\end{figure}
\begin{table}[t]\centering\small
\begin{tabular}{lrrrrr}\toprule
Model & Perso-Arabic & Roman & Gap [95\% CI] & Tokens PA & Tokens Roman\\\midrule
Gemma 4 E4B & 72.8\% & 50.2\% & +22.6 [+19.8, +25.4] & 38.4 & 35.6\\
Qwen3.5-4B-Base & 62.0\% & 47.1\% & +14.9 [+12.0, +17.7] & 48.6 & 37.7\\
Qwen3-4B & 53.2\% & 44.2\% & +8.9 [+6.2, +11.8] & 53.1 & 39.8\\
Qwen3.5-2B-Base & 52.6\% & 47.4\% & +5.2 [+2.2, +8.2] & 48.6 & 37.7\\
Tiny Aya Base & 47.4\% & 48.4\% & $-$0.9 [$-$3.6, +1.7] & 48.3 & 35.6\\
\midrule
Mean over models & & & +10.1 [+8.4, +11.9] & &\\
\bottomrule\end{tabular}\caption{Accuracy on 2{,}000 items (PMI scoring, chance 25\%). Gap is Perso-Arabic minus Roman in percentage points. Tokens are mean tokens per item (start plus true ending). Gaps are computed from unrounded accuracies and can differ by 0.1 from the difference of the rounded columns. Intervals are paired bootstrap, 10{,}000 resamples.}\label{tab:main}\end{table}
Table~\ref{tab:main} and Figure~\ref{fig:acc} give the main result. Accuracy is lower in Roman script for four of five models. The mean gap is $+10.1$ points (95\% interval $+8.4$ to $+11.9$). The gaps differ widely. Gemma 4 E4B drops 22.6 points, Qwen3.5-4B-Base 14.9, Qwen3-4B 8.9 and Qwen3.5-2B-Base 5.2, while Tiny Aya Base shows no clear difference ($-0.9$, interval $-3.6$ to $+1.7$). Paired exact tests agree with the intervals: four models answer more items correctly in \pa{} than in Roman script only (Holm-adjusted $p<0.002$ for each; for Gemma 4 E4B 685 items are right only in \pa{} script and 234 only in Roman), and Tiny Aya Base shows no difference (368 against 387 items, $p=0.51$). The sensitivity scores give the same picture with some changes. The mean gap is $+14.0$ (interval $+12.1$ to $+15.8$) for raw likelihood and $+10.4$ ($+8.3$ to $+12.6$) for length-normalized likelihood. Under raw likelihood Qwen3-4B ($+7.8$) and Qwen3.5-2B-Base ($+10.7$) swap places and Tiny Aya Base has a small positive gap ($+1.1$, $-1.1$ to $+3.4$). The mean also depends on the model set: without Gemma 4 E4B it is $+7.0$, without Tiny Aya Base $+12.9$, and the median over the five models is $+8.9$.

\subsection{Token cost}
Roman text takes fewer tokens than \pa{} text for every model (Table~\ref{tab:main}). The difference is 13.3 tokens per item for Qwen3-4B (53.1 against 39.8), 10.9 for the Qwen3.5 models, 12.7 for Tiny Aya Base and 2.8 for Gemma 4. A difference in token count alone does not account for the ordering of the gaps across these five models. Gemma 4 has the smallest token difference and the largest accuracy gap, and Tiny Aya Base has a large token difference and no gap. Two of the five models share a tokenizer, and we counted tokens only for the context and true ending, so this is a coarse check. The Roman text is cheaper to process, but the models do worse on it.

\subsection{Recovery by transliteration}
\begin{table}[t]\centering\small
\begin{tabular}{lrrrrr}\toprule
Model & Roman & Translit. & Recovery [95\% CI] & Remaining gap [95\% CI]\\\midrule
Gemma 4 E4B & 50.2\% & 65.9\% & +15.7 [+12.8, +18.6] & +6.9 [+5.2, +8.5]\\
Qwen3.5-4B-Base & 47.1\% & 57.2\% & +10.2 [+7.2, +13.1] & +4.8 [+3.0, +6.5]\\
Qwen3-4B & 44.2\% & 48.1\% & +3.9 [+0.9, +6.7] & +5.1 [+3.4, +6.9]\\
Qwen3.5-2B-Base & 47.4\% & 49.4\% & +2.0 [$-$0.9, +4.9] & +3.2 [+1.5, +5.0]\\
Tiny Aya Base & 48.4\% & 45.5\% & $-$2.9 [$-$5.6, $-$0.1] & +1.9 [+0.2, +3.6]\\
\midrule
Mean over models & & & +5.8 [+4.0, +7.5] & +4.4 [+3.5, +5.3]\\
\bottomrule\end{tabular}\caption{Effect of transliterating Roman text back to Perso-Arabic script. Recovery is transliterated minus Roman accuracy; remaining gap is Perso-Arabic minus transliterated accuracy, in points.}\label{tab:recovery}\end{table}
Converting the Roman text back to \pa{} script raises accuracy for the models that understand \pa{} Sindhi (Table~\ref{tab:recovery}). The mean recovery is $+5.8$ points (interval $+4.0$ to $+7.5$), about 57\% of the mean gap. Gemma 4 E4B recovers 15.7 points, 70\% of its gap, and Qwen3.5-4B-Base 10.2. For Qwen3.5-2B-Base the interval includes zero ($+2.0$, $-0.9$ to $+4.9$), and Tiny Aya Base is slightly lower after conversion ($-2.9$, $-5.6$ to $-0.1$). A gap remains for every model, on average $+4.4$ points ($+3.5$ to $+5.3$). The mean recovery under raw and length-normalized scores is $+6.3$ ($+4.4$ to $+8.1$) and $+3.0$ ($+1.0$ to $+5.2$). The converted text is \pa{} Sindhi with some wrong words, so the remaining gap includes the cost of conversion errors. It may also include information that romanization loses, such as vowels that the Roman spelling leaves out or spellings that fit more than one word.

\subsection{Does a better conversion close the gap?}
\begin{table}[t]\centering\small
\begin{tabular}{crrrrr}\toprule
Group & Word acc. range & Perso-Arabic & Roman & Recovery & Remaining gap [95\% CI]\\\midrule
1 & 50--83\% & 58.8\% & 49.9\% & +1.8 & +7.0 [+4.8, +9.3]\\
2 & 83--89\% & 57.7\% & 49.0\% & +3.4 & +5.4 [+3.6, +7.2]\\
3 & 89--93\% & 56.0\% & 45.2\% & +7.5 & +3.4 [+1.6, +5.1]\\
4 & 93--100\% & 57.8\% & 45.8\% & +10.4 & +1.7 [+0.1, +3.2]\\
\bottomrule\end{tabular}\caption{Items split into four equal groups by the transliterator's word accuracy on that item; means over the five models (500 items per group).}\label{tab:dose}\end{table}
If conversion errors cause the remaining gap, items converted more accurately should show a smaller gap. We split the items into four equal groups by the transliterator's word accuracy on each item (Table~\ref{tab:dose}). The remaining gap falls from $+7.0$ points in the group with the lowest word accuracy (50 to 83\%) to $+1.7$ ($+0.1$ to $+3.2$) in the group with the highest (93 to 100\%). Over the four groups, the remaining gap falls by 2.7 points for each 10 points of word accuracy (interval $-4.1$ to $-1.4$). Accuracy on the original \pa{} items varies little across groups (56.0 to 58.8\%), so the trend does not come from the original items being easier in the better-converted groups. Roman accuracy does vary (45.2 to 49.9\%) and is highest in the groups that convert worst, which is why we use the remaining gap and not recovery as the main measure here. This is an association across items, not an experiment. Items with high word accuracy may also differ in other ways, such as fewer rare words, names or ambiguous spellings. A logistic regression on correctness of the transliterated item, with model fixed effects and standard errors clustered by item, gives an odds ratio of 1.11 (95\% interval 1.03 to 1.19) for each 10 points of item word accuracy. When we also control for whether the same model answered the \pa{} version correctly, sentence length and the trigram baseline, the odds ratio is 1.22 (1.11 to 1.34). The association remains after these controls. The pattern is consistent with conversion error causing part of the remaining gap, and we did not test it further.

\subsection{How far above surface cues?}
\begin{table}[t]\centering\small
\begin{tabular}{lrrr}\toprule
Model & Perso-Arabic & Roman & Transliterated\\\midrule
Gemma 4 E4B & +28.3 [+25.5, +31.1] & +5.1 [+2.5, +7.7] & +22.9 [+20.1, +25.8]\\
Qwen3.5-4B-Base & +17.6 [+14.8, +20.4] & +1.9 [$-$0.7, +4.6] & +14.2 [+11.3, +17.2]\\
Qwen3-4B & +8.8 [+5.9, +11.7] & $-$0.9 [$-$3.5, +1.8] & +5.1 [+2.2, +8.0]\\
Qwen3.5-2B-Base & +8.2 [+5.3, +11.1] & +2.2 [$-$0.3, +4.8] & +6.4 [+3.5, +9.2]\\
Tiny Aya Base & +3.0 [+0.4, +5.7] & +3.2 [+0.5, +5.9] & +2.5 [$-$0.1, +5.1]\\
\midrule
Mean over models & +13.2 [+10.9, +15.5] & +2.3 [+0.2, +4.4] & +10.2 [+7.9, +12.6]\\
Baseline accuracy & 44.4\% & 45.1\% & 43.0\%\\
\bottomrule\end{tabular}\caption{Model accuracy minus the strongest no-model baseline (character trigram overlap), in points, 2{,}000 items.}\label{tab:baseline}\end{table}
The strongest baseline that uses no model is character-trigram overlap: 44.4\% on \pa{}, 45.1\% on Roman and 43.0\% on transliterated text. Word overlap reaches 36.4\% on \pa{} and 39.9\% on Roman, and the longest or shortest ending about 22 to 23\%. On \pa{} text the models beat the trigram baseline by 13.2 points on average (interval $+10.9$ to $+15.5$). On Roman text they beat it by 2.3 points ($+0.2$ to $+4.4$), and only Gemma 4 E4B ($+5.1$) and Tiny Aya Base ($+3.2$) have intervals that exclude zero (Table~\ref{tab:baseline}). Qwen3-4B is not distinguishable from the baseline ($-0.9$). Roman accuracy of 44 to 50\% is therefore close to what surface overlap alone achieves, and Qwen3-4B cannot be told apart from the baseline. In Roman script, the benchmark mostly separates models that have some Sindhi knowledge from those that do not, and it may be too easy to solve from overlap to show differences between models. A harder set of distractors could make the measured gap larger or smaller, and we did not test it.

\subsection{Where the gap sits}\label{sec:subsets}
\begin{table}[t]\centering\small
\begin{tabular}{lrrrr}\toprule
Items & Count & Perso-Arabic & Roman & Gap [95\% CI]\\\midrule
Trigram baseline wrong in both scripts & 825 & 50.2\% & 33.2\% & +17.0 [+14.4, +19.6]\\
Trigram baseline right in both scripts & 616 & 68.9\% & 70.6\% & $-$1.7 [$-$4.5, +1.2]\\
\bottomrule\end{tabular}\caption{Accuracy by script on items split by whether the character-trigram baseline answers them correctly (means over the five models). The remaining 559 items are right in one script only. The split uses no model output.}\label{tab:subsets}\end{table}
Roman and \pa{} versions of an item share its length and its wrong endings, but not its surface cues. Table~\ref{tab:subsets} splits the items by whether the character-trigram baseline answers them correctly. On the 825 items that the baseline gets wrong in both scripts, the mean gap is $+17.0$ points ($+14.4$ to $+19.6$): \pa{} accuracy is 50.2\% and Roman accuracy 33.2\%, close to chance. The gap is $+32.0$ for Gemma 4 E4B, $+23.3$ for Qwen3.5-4B-Base, $+16.6$ for Qwen3-4B and $+14.7$ for Qwen3.5-2B-Base, and $-1.6$ for Tiny Aya Base. On the 616 items that the baseline gets right in both scripts, there is no mean gap ($-1.7$, $-4.5$ to $+1.2$), and accuracy is about 70\% in both. A logistic regression over all models and items gives an odds ratio of 0.49 (0.45 to 0.55) for Roman against \pa{} script after controlling for sentence length and baseline success, which corresponds to an average gap of 10.3 points. The Roman penalty is smaller on items the baseline gets right (odds ratio 0.90 against 0.49 on the others).

Taken together, this suggests that the models answer Roman items mostly when surface overlap gives the answer, and that the \pa{} advantage appears on the items where it does not. The split is exploratory and was chosen after the main results. Because it conditions on a baseline that is itself an overlap measure, it does not show that models understand \pa{} text on the hard items, only that they are more accurate there than in Roman script.

\subsection{Memorization check}
Models may have seen the Wikipedia sentences behind the main items. On the 300 fresh items, accuracy in \pa{} script is higher than on the main items for all five models, by 5.1 points on average (interval $+1.3$ to $+9.0$). Memorization of the main items would push the difference the other way. The fresh set is also easier for the baseline (47.0\% against 44.4\%). The model margin over the baseline differs by only 2.5 points between the two sets (interval $-3.9$ to $+8.9$). We did not detect a memorization effect on \pa{} accuracy, but the test has little power: the interval for the margin difference allows an inflation of about 4 points. It also covers \pa{} text only. If models had memorized the public \pa{} Wikipedia text but not the Roman spellings written by annotators, the \pa{} side and so the gap would be inflated, and this check cannot rule that out. The fresh set differs from the main set in other ways. On reading it, we found many sentences about places and directions, so it appears skewed toward geography and more formulaic; we did not measure this.

\subsection{Human reference}
The annotator answered 46 of 50 items correctly (92\%, 95\% interval 81 to 97\%): 23 of 25 in \pa{} script and 23 of 25 in Roman script. The first annotator, one of the authors, answered 27 of 30 pilot items correctly. Both results show that the items can be answered by a native speaker. With 25 items per script, the second result cannot show whether the human scripts differ by small amounts (the interval for a difference between scripts is roughly $\pm 28$ points). The annotator's 92\% in Roman is well above the best model's 50.2\% on the full set. We do not use the model scores on the 50 human items to estimate a gap: 25 items per script is too few (the interval for one script is about $\pm 19$ points).

\section{Discussion}
Most of the five models do worse on Roman Sindhi than on \pa{} Sindhi, even though the Roman text is cheaper to tokenize and our annotator got 23 of 25 right in each script. The loss is large for the strongest \pa{} model (Gemma 4 E4B, 72.8\% against 50.2\%) and small for weaker ones whose \pa{} accuracy is already close to the baseline, so part of that pattern is a floor effect. Tiny Aya Base, which does not list Sindhi, scores the same in both scripts, as expected if the gap reflects knowledge acquired in \pa{} script. No model shows Roman competence clearly beyond surface overlap, and the gap is concentrated on items where overlap does not give the answer (Section~\ref{sec:subsets}). We did not test how the models acquired their Sindhi.

Transliteration helps, with limits. For a user who writes in Roman letters, a conversion step in front of a model recovers on average about 57\% of the gap, but the benefit depends on the model (15.7 points for Gemma 4 E4B, none for the weakest) and on the conversion accuracy of each sentence. Our transliterator converts 87\% of words correctly on the items. Whether a better converter would close the gap fully, or whether sentence-level conversion would do better than word-level conversion, remains open. The dose-response result is consistent with conversion quality being one factor, but it is an association across items and does not show cause.

The surface-cue result matters for anyone building on this benchmark. A model that uses only character overlap scores 45\% on Roman text, so gains of a few points are hard to separate from overlap. Reporting results separately on items that overlap does and does not solve, as in Section~\ref{sec:subsets}, gives a clearer reading, and a set with distractors chosen to defeat overlap would be a natural next version.

\section{Limitations}\label{sec:limits}
\begin{itemize}
\item \textbf{One task, five small models.} All models have 2B to 4B parameters and one is post-trained while others are base models; Gemma 4 E4B's checkpoint type is unclear; Tiny Aya Base does not list Sindhi. Mean intervals cover these five models only. We make no claim about larger models.
\item \textbf{Constructed task.} Sentence completion with sentences cut in half is not a real user task. Distractors may be easier in one script.
\item \textbf{One romanization per sentence.} Roman Sindhi spelling varies between writers, and Dakshina gives one version per sentence. Our results describe this style only.
\item \textbf{Analyses chosen after the fact.} The easy and hard split, the paired tests and the regressions were added after the first results.
\item \textbf{Baselines chosen after the fact.} The no-model baselines were defined after the model results. The transliterator was refined after reading errors from its first version, though before any language model scored its output, and its training words come from the same source as the test sentences.
\item \textbf{Model set.} The mean gap depends on which models are included (Section~\ref{sec:gap}). Intervals reflect sampling of items, not of models.
\item \textbf{Possible memorization.} The source text is Wikipedia. The fresh-item check did not detect an effect on \pa{} accuracy, but it is small, covers \pa{} text only, and the fresh set differs from the main set in topic. It cannot rule out an inflated gap.
\item \textbf{Human reference.} One annotator answered 50 items, from one dialect area, and was a member of the project team. This is not an independent panel.
\item \textbf{Surface floor.} Roman accuracy is near a no-model baseline, which may hide differences between models.
\end{itemize}

\section*{Ethics, data and availability}
All text comes from Wikipedia sentences already released in Dakshina and from Sindhi Wikipedia articles, both under CC BY-SA 4.0. No private data were collected. The annotator agreed to publication of anonymous answers. The data and code are released under CC BY-SA 4.0 and Apache-2.0 respectively; Tiny Aya Base weights are not redistributed. We ask users not to train on the items. Code, data and results: \url{https://github.com/alinawazcode/ba-lipi}; archive DOI \href{https://doi.org/10.5281/zenodo.25598334}{10.5281/zenodo.25598334}; also on Hugging Face (\texttt{alinawazmahar/ba-lipi}) and Kaggle (\texttt{alinawaz06/balipi}).

\paragraph{Author contributions.} Ali Nawaz led the project: conceptualization, methodology, software, investigation, formal analysis, data curation, visualization, project administration and writing of the original draft. Muqadas Fareed and Ameer Amanullah Sanjrani contributed to validation of the benchmark with human reference answers.
\paragraph{Funding.} This work received no external funding.
\paragraph{Competing interests.} The authors declare no competing interests.
\paragraph{Use of AI tools.} An AI assistant (Claude, Anthropic) helped write the code, the documentation and the text of this paper. The authors designed the study, ran the experiments, checked the results and take responsibility for the content.

\bibliographystyle{plainnat}
\bibliography{refs}
\end{document}